\documentclass[letterpaper]{article} 
\usepackage[preprint]{aaai2027} 
\usepackage[hyphens]{url} 
\usepackage{graphicx} 
\usepackage{natbib} 
\usepackage{caption} 
\usepackage{booktabs}
\usepackage{colortbl}
\usepackage{tabularx}
\newcolumntype{Y}{>{\centering\arraybackslash}X}
\newcolumntype{L}{>{\raggedright\arraybackslash}X}
\usepackage{amsmath}
\usepackage{newtxmath}
\usepackage{algorithm}
\usepackage{algorithmic}
\newcommand{\tabtop}{\specialrule{\heavyrulewidth}{\abovetopsep}{0pt}}
\newcommand{\tabmid}{\specialrule{\lightrulewidth}{0pt}{\belowrulesep}}

\definecolor{tablegray}{gray}{0.93}
\definecolor{oursrow}{HTML}{DEF0EE}
\newcommand{\tablegroup}[2]{\multicolumn{#1}{l}{\textbf{\textit{#2}}}\\}
\newcommand{\tablegroupat}[2]{\multicolumn{#1}{@{\hspace{4pt}}l}{\textbf{\textit{#2}}}\\}

\title{ForeAct: Training Autoregressive LLM Agents to Look Ahead, Not by Searching}
\author{
    Taoran Fu\textsuperscript{\rm 1}\equalcontrib,
    Ziqian Wang\textsuperscript{\rm 2}\equalcontrib\corresponding,
    Shugong Xu\textsuperscript{\rm 1}
}
\affiliations{
    \textsuperscript{\rm 1}Xi'an Jiaotong-Liverpool University\\
    \textsuperscript{\rm 2}Beijing Institute of Technology, Zhuhai\\
    Taoran.Fu26@student.xjtlu.edu.cn, ziqianwang@bit.edu.cn, Shugong.Xu@xjtlu.edu.cn
}

\newcommand{\foreact}{\textsc{ForeAct}}
\newcommand{\react}{\textsc{ReAct}}
\newcommand{\lap}{\textsc{LAP}}
\newcommand{\pcr}{\textsc{PCR}}
\newcommand{\eld}{\textsc{ELD}}
\newcommand{\mtp}{\textsc{MTP}}
\newcommand{\actions}{\mathcal{A}}
\newcommand{\sketches}{\mathcal{Z}}
\newcommand{\loss}{\mathcal{L}}
\newcommand{\lfut}{\mathcal{L}_{\mathrm{fut}}}
\newcommand{\lcons}{\mathcal{L}_{\mathrm{cons}}}
\newcommand{\lntp}{\mathcal{L}_{\mathrm{NTP}}}
\newcommand{\sg}{\mathrm{sg}}

\newcommand{\distillgain}{\ensuremath{+0.7}}
\newcommand{\combinedavg}{\ensuremath{52.6\%}}
\newcommand{\forecastonlygain}{\ensuremath{1.2}}

\begin{document}
\maketitle

\begin{abstract}
Autoregressive LLM agents decode one action at a time, yet their next-token objective never asks the representation to encode whether future actions remain feasible.
The result is \emph{action myopia}: agents walk into irreversible dead ends on tasks that demand lookahead.
Diffusion language models owe part of their planning advantage to jointly predicting future tokens, and \foreact{} brings this joint prediction into agent training at action granularity, without test-time search.
Two objectives act on lightweight heads attached to action-boundary states.
Latent Future-Action Prediction forecasts distributions over future action sketches estimated from offline teacher continuations, while Plan-Consistency Regularization keeps successive forecasts consistent as the environment branches.
The heads are removed at deployment, leaving the unchanged single-pass \react{} loop.
Finetuned separately on $\tau^2$-Bench Airline and Retail, AppWorld, and SWE-bench Verified, \foreact{} improves macro-average success by 8.6 points over a \react{} agent finetuned on the same demonstrations, 4.3 times the gain of a deployment-matched multi-token-prediction control.
On $\tau^2$-Bench, dead-end entry falls from 9.7\% to 3.4\%. The effective lookahead depth, the farthest future action whose information still changes the next decision, rises from 2.1 to 6.5 actions on Airline and from 2.2 to 6.1 on Retail, a roughly threefold gain.
\end{abstract}

\section{Introduction}

\begin{figure}[t]
\centering
\includegraphics[width=\columnwidth]{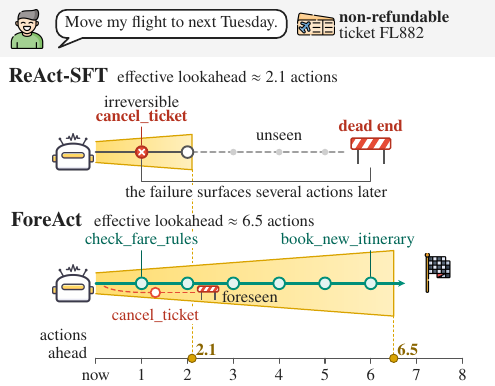}
\caption{One $\tau^2$-Airline request, two agents (schematic). Beams show the probed effective lookahead (\eld{}) to scale. \react{}-SFT, a \react{} agent finetuned on successful demonstrations, cancels the non-refundable ticket and hits a dead end. \foreact{} foresees it and checks the fare rules first.}
\label{fig:teaser}
\end{figure}

Refunds, cancellations, and file deletions cannot be undone, and LLM agents increasingly perform them on behalf of users.
Ask an agent to move a flight to next Tuesday, and canceling the current ticket looks like a reasonable early step.
If the fare turns out to be non-refundable, the task is lost several actions before any error appears.
Figure~\ref{fig:teaser} follows this request through two agents.

Whether agents conduct multimodal deep research~\citep{zeng2026visiondr,fang2026videodr}, discover joinable tables~\citep{liu2026hyperjoin}, or align heterogeneous knowledge graphs~\citep{zhao2025unsupervised}, the dominant interface is autoregressive. Given a goal and the interaction history, a policy decodes one action, waits for the observation, and decodes the next.
\react{} popularized this loop~\citep{yao2023react}.
Next-token prediction, however, rewards an action that is plausible given the history but never asks the representation to encode whether the rest of the task remains feasible.
When an action is irreversible, a locally plausible choice can leave no valid completion.
We call this failure \emph{action myopia}.

How far ahead does a finetuned agent actually look?
An intervention probe that removes future-action information from the agent's state shows that \react{}-SFT has an effective lookahead depth (\eld{}) of about two actions, and scaling the backbone from 4B to 32B lifts it only to $2.5$.

Two lines of work look further ahead.
Test-time search, such as Tree of Thoughts and LATS, expands candidate branches before committing to an action~\citep{yao2023tree,zhou2024lats}, which multiplies inference cost.
Training-time future prediction, such as multi-token and future summary prediction, keeps inference cheap but predicts surface tokens or a single summarized future~\citep{gloeckle2024multitoken,mahajan2026fsp}.
Diffusion language models suggest a third route. Part of their planning advantage has been traced to jointly predicting unknown future tokens~\citep{he2026latent}, a signal that one-step agent training lacks at the level of actions.

Bringing joint future prediction into agent training raises two problems.
First, an agent's future is not a fixed sequence, because tool outputs and user replies can send an episode down different branches. One demonstrated continuation is therefore a biased target, and surface tokens spend capacity on formatting rather than on decisions.
Second, forecasts made at consecutive steps refer to the same future actions and should agree, yet forcing them to agree across stochastic observations blurs branches that are genuinely distinct.

We propose \textbf{\foreact{}}, which addresses both problems with two objectives applied to action-boundary states during finetuning.
Latent Future-Action Prediction (\lap{}) trains lightweight forecasting heads to predict, for each future horizon, the distribution over semantic action sketches estimated from several teacher continuations.
Plan-Consistency Regularization (\pcr{}) aligns each forecast with the forecast made one step later and down-weights this alignment where the sampled branches disagree.
In the default deployment, mode~A, the heads are removed and the agent runs the unchanged single-pass \react{} loop. An optional mode~B keeps them to rerank a few candidate actions.

Our contributions are summarized as follows.
\begin{itemize}
\item \textbf{Action-level future prediction.} \lap{} and \pcr{} train action-boundary states to encode branch-consistent distributions over future decisions, without changing the deployed architecture or adding inference tokens.
\item \textbf{A measurement of lookahead.} An intervention probe measures how far ahead a finetuned policy looks.
\item \textbf{Evidence across four settings.} \foreact{} gains $8.6$ points on average, $4.3\times$ the gain of a deployment-matched multi-token-prediction control, cuts dead-end entry on $\tau^2$-Bench from $9.7\%$ to $3.4\%$, and extends the probed horizon to $6.5$ actions. Removing \pcr{} erases the gain.
\end{itemize}

\section{Related Work}

\paragraph{Agent finetuning and reinforcement learning.}
Language agents are commonly finetuned on expert trajectories~\citep{chen2023fireact,zeng2024agenttuning}, contrasted with failed explorations~\citep{song2024eto}, or optimized with multi-turn reinforcement learning~\citep{zhou2024archer}.
Recent work self-distills multi-turn tool use~\citep{xu2026dart}, synthesizes multimodal search trajectories~\citep{zhang2026deepvoyager}, values training samples hierarchically~\citep{xiao2026points}, makes on-policy distillation search-aware~\citep{guo2026searchaware}, learns retrieval as a sequence of decisions~\citep{chen2026learning}, and trains on self-generated rewards~\citep{lin2026cec}. WKM further augments such training with learned world knowledge~\citep{wkm2024}.
None of these approaches trains the policy to predict per-horizon distributions over future action sketches, the signal that \foreact{} supplies.

\paragraph{Inference-time planning.}
Reflexion adds verbal feedback across trials~\citep{shinn2023reflexion}, multi-agent LLMs collaborate with small models~\citep{zhao2024zeroshot}, memory-augmented prompt repair revises inputs at test time~\citep{chan2026memoria}, Tree of Thoughts searches over intermediate thoughts~\citep{yao2023tree}, LATS searches over candidate actions with environment feedback~\citep{zhou2024lats}, Plan-and-Act generates structured high-level plans~\citep{planandact2025}, and PreAct augments \react{} with predictions that inform later reasoning~\citep{preact2025}.
Planning without Search refines proposed reasoning steps with an offline-trained goal-conditioned critic~\citep{hong2025planning}, WebDreamer simulates candidate trajectories with an LLM world model~\citep{webdreamer2025}, and SABER and OODA-Tool safeguard mutating actions and multi-turn tool calls at runtime~\citep{cuadron2026saber,guo2026ooda}.
\foreact{} only changes training and composes with these methods and with KV-cache compression by step pruning~\citep{wu2026taskaware} or attention centrality~\citep{wu2026centralkv}.

\paragraph{Future-prediction objectives.}
Multi-token prediction trains a shared trunk to predict several future tokens~\citep{gloeckle2024multitoken}, DeepSeek-V3 adopts a related objective~\citep{deepseek2024v3}, and \citet{he2026latent} transfer joint prediction to autoregressive models through an auxiliary multi-token objective that supplies masked future positions at inference.
Coconut feeds a continuous hidden state back as the next reasoning input~\citep{coconut2025}, LAPA pretrains on latent actions learned from videos~\citep{lapa2025}, successor representations predict expected future state occupancies~\citep{dayan1993improving}, and UNREAL adds reward-prediction and pixel-control auxiliary tasks~\citep{jaderberg2017unreal}.
Semformer trains planning tokens to predict representations of the continuation and keeps them at inference~\citep{yin2024semformer}, whereas future summary prediction trains an auxiliary head on a compact summary of one future and discards it after training~\citep{mahajan2026fsp}.
\foreact{} also discards its heads, but its targets are per-horizon distributions over environment-visible action sketches, a lossy code of the future~\citep{zhang2026icl,xi2026cost}, estimated from multiple continuations and coupled across consecutive steps.

\section{Measuring Action Myopia}
\label{sec:pilot}

\begin{figure*}[t]
\centering
\includegraphics[width=\textwidth]{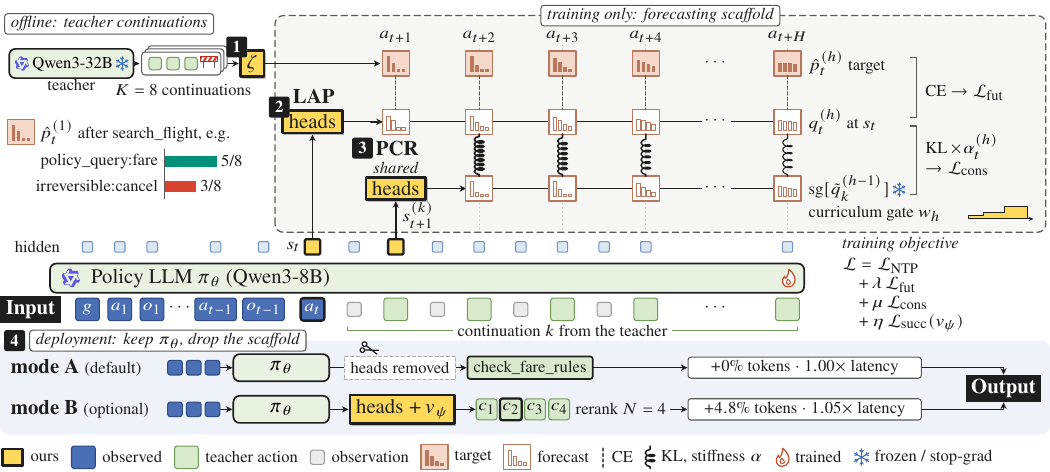}
\caption{\foreact{} training and deployment. Each column of the training scaffold is one future action $a_{t+h}$. (1) A frozen Qwen3-32B teacher samples $K=8$ continuations per sampled prefix, and the sketch map $\zeta$ turns them into per-horizon targets $\hat p_t^{(h)}$. (2) \lap{} attaches one head per horizon to the boundary state $s_t$ and fits each forecast $q_t^{(h)}$ to its target by cross-entropy, with the curriculum gate $w_h$ opening longer horizons later in training. (3) \pcr{} ties $q_t^{(h)}$ to the stop-gradient forecast of the same action made one step later along continuation $k$. The spring stiffness is the branch weight $\alpha_t^{(h)}$, which relaxes the tie where continuations disagree. (4) Mode~A removes every head and serves the finetuned policy at the cost of \react{}-SFT, while mode~B keeps the forecasting heads and the success head $v_\psi$ to rerank $N=4$ candidate actions.}
\label{fig:method}
\end{figure*}

An episode alternates actions and observations, $(g,a_1,o_1,a_2,o_2,\ldots)$, where $g$ is the task goal and each action $a_t\in\actions$ is a verbose tool call.
The boundary state $s_t$ is the final-layer hidden state at the last token of $a_t$, before $o_t$ is observed.
A sketch map $\zeta:\actions\rightarrow\sketches$ assigns each action a semantic label from a small set, such as tool type $\times$ primary argument slot, and $z_{t+h}=\zeta(a_{t+h})$ is the sketch of the $h$th action after $a_t$.

To measure how far ahead a trained agent looks, we follow nullspace removal and amnesic probing~\citep{ravfogel2020null,elazar2021amnesic}.
For each horizon $h$, we fit a linear probe from $s_t$ to $z_{t+h}$, remove the probe's subspace from $s_t$, append the real observation $o_t$, and measure the shift in the next-action distribution. Removing an equal-rank random subspace from the same states gives the control.
Let $\Delta_h$ be the shift under probe removal minus the shift under random removal.
The effective lookahead depth (\eld{}) is the horizon at which $\Delta_h$ first turns from positive to non-positive, linearly interpolated and averaged over five seeds.
\eld{} thus measures how far ahead decision-relevant information reaches, not the length of an explicit plan.

\react{}-SFT has an \eld{} of $2.1$ actions on $\tau^2$-Airline and $2.2$ on $\tau^2$-Retail, while a deployment-matched multi-token-prediction control, Token-\mtp{}, reaches $2.7$ and $2.8$.
Scaling the \react{}-SFT backbone from 4B to 32B lifts \eld{} only from $1.8$ to $2.5$.
As a control task~\citep{hewitt2019designing}, probe accuracy falls to chance when labels are permuted within each horizon.

\section{Method}
\label{sec:method}

\foreact{} shapes the boundary state $s_t$ during finetuning so that it carries information about future decisions, and then removes every component that the deployed policy does not need.
Figure~\ref{fig:method} shows the pipeline and Table~\ref{tab:notation} lists the notation.
We follow one decision point from the opening flight change, where the agent has just called \textit{search\_flight} and $s_t$ is the boundary state after this call.

Because $s_t$ is read after $a_t$ has been emitted, its supervision does not score $a_t$ directly.
It reaches the policy along two paths.
First, it reshapes the representations at the position of $a_t$, which later tokens attend to when the policy selects $a_{t+1}$ after observing $o_t$.
Second, it updates trunk weights shared by every position, so every later boundary state is produced by the shaped trunk.

\begin{table}[t]
\centering
\small
\begin{tabularx}{\columnwidth}{lL}
\specialrule{\heavyrulewidth}{\abovetopsep}{0pt}
\rowcolor{tablegray}\textbf{Symbol} & \textbf{Meaning} \\
\specialrule{\lightrulewidth}{0pt}{\belowrulesep}
$g$, $a_t\in\actions$, $o_t$ & goal, verbose tool call, observation \\
$s_t$ & boundary state after $a_t$, before $o_t$ \\
$\zeta:\actions\rightarrow\sketches$ & sketch map to semantic labels \\
$h\in\{1,\ldots,H\}$ & forecast horizon, in actions \\
$K$, $\mathcal{K}_{t,h}$ & continuations; those valid at $h$ \\
$\hat p_t^{(h)}$ & teacher sketch distribution at $h$ \\
$q_\phi^{(h)}(\cdot\mid s_t)$ & forecasting head for horizon $h$ \\
$w_h$, $\alpha_t^{(h)}$ & curriculum gate, branch weight \\
$v_\psi$ & stop-gradient success head \\
$\lambda,\mu,\eta$ & loss weights \\
\bottomrule
\end{tabularx}
\caption{Notation.}
\label{tab:notation}
\end{table}

\subsection{Multi-Horizon Targets from Teacher Continuations}

The demonstrated trajectory contains one future, but the environment supports many, so \foreact{} estimates a distribution over futures from several continuations of the same prefix.
We collect successful demonstrations and labeled failures, because failures identify sketch sequences that approach a dead end.
From each trajectory we sample $20$--$30\%$ of the prefixes, prioritizing positions that follow high-entropy observations, where the correct continuation depends on a tool response or user update that the earlier state could not anticipate.
Conditioned on each sampled prefix and its executed action $a_t$, a Qwen3-32B teacher generates $K=8$ independent continuations truncated after $H=8$ future actions.
On $\tau^2$-Bench, each continuation resamples both the teacher's actions and the simulated user's replies. AppWorld and SWE-bench Verified are deterministic given the action, so their continuations differ only in the teacher's actions.

The sketch map $\zeta$ turns each continuation into a sequence of sketches.
For tool-calling tasks, a sketch keeps the tool name and the primary argument slot and drops values that do not change the decision. For SWE-bench, the sketch distinguishes inspection, search, edit, and test operations and keeps the edited component.
The map also keeps actions with different consequences apart, so reversible and irreversible operations of the same tool receive different labels.
The resulting maps have $|\sketches|=41$ labels for $\tau^2$-Airline, $58$ for $\tau^2$-Retail, $132$ for AppWorld, and $96$ for SWE-bench Verified.
The per-horizon target is the empirical sketch distribution over the continuations that reach horizon $h$:
\begin{equation}
\hat p_t^{(h)}(z)=\frac{1}{|\mathcal{K}_{t,h}|}\sum_{k\in\mathcal{K}_{t,h}}
\mathbf{1}\!\left[\zeta(a_{t+h}^{(k)})=z\right],
\label{eq:target}
\end{equation}
where $\mathcal{K}_{t,h}$ indexes the continuations with a valid $h$th future action and $\mathbf{1}[\cdot]$ is the indicator.
Whether a continuation counts at horizon $h$ depends only on its length, however it ends, and horizons without any valid continuation are masked.
In the running example, if five of eight continuations next check the fare rules and three cancel the ticket, $\hat p_t^{(1)}$ puts $5/8$ on \textit{policy\_query:fare} and $3/8$ on \textit{irreversible:cancel}.
Failed and dead-end continuations are kept on purpose. On $\tau^2$-Bench, $18.6\%$ of continuations reach a dead end within $H$ actions and $34.2\%$ fail, after only $8.4\%$ are dropped as unparseable or too short.

\subsection{Latent Future-Action Prediction (\lap{})}

\foreact{} attaches one lightweight head per horizon, $q_\phi^{(h)}(\cdot\mid s_t)$ for $h\in\{1,\ldots,H\}$, and trains it against the soft target with the cross-entropy
\begin{equation}
\lfut=-\frac{1}{|\mathcal{V}|}\sum_{(t,h)\in\mathcal{V}}w_h
\sum_{z\in\sketches}\hat p_t^{(h)}(z)\log q_\phi^{(h)}(z\mid s_t),
\label{eq:lap}
\end{equation}
where $\mathcal{V}$ is the set of valid prefix--horizon pairs in a minibatch.
The curriculum gate $w_h\in\{0,1\}$ opens short horizons first, with $h\le2$ during the first $25\%$ of updates, $h\le4$ until $60\%$, and all $h\le H$ afterward.
Equation~\ref{eq:lap} trains $H$ per-horizon marginals from one state, and in the running example it asks $s_t$ to encode that a cancellation is a likely next move.
Trained alone, each head fits whichever continuations the teacher sampled, and nothing makes the step-$t$ forecast agree with the one made after the next observation.

\subsection{Plan-Consistency Regularization (\pcr{})}

The forecast $q_t^{(h)}$ made at $s_t$ and the forecast made one step later both refer to the same future action $a_{t+h}$.
Let $\tilde q_{k}$ be this later forecast, read by head $h-1$ at the boundary state $s_{t+1}^{(k)}$ after the next action of continuation $k$.
\pcr{} pulls the earlier forecast toward the later one, averaged over the continuations that branch after $a_t$. For $h\ge2$,
\begin{equation}
\lcons=\frac{1}{|\mathcal{V}|}\sum_{(t,h)\in\mathcal{V}}
\frac{\alpha_t^{(h)}}{|\mathcal{K}_{t,h}|}\sum_{k\in\mathcal{K}_{t,h}}
\mathrm{KL}\bigl(\sg[\tilde q_{k}]\,\|\,q_t^{(h)}\bigr),
\label{eq:pcr}
\end{equation}
where $\sg$ stops gradients, so information flows from the better-informed later forecast to the earlier one.
With the entropy normalized by $\log\min(|\mathcal{K}_{t,h}|,|\sketches|)$, the branch weight is $\alpha_t^{(h)}=1-\operatorname{ent}(\hat p_t^{(h)})$, and $\alpha_t^{(h)}=1$ when this denominator vanishes.
Where the teacher continuations agree, the weight is high and the two forecasts are tied closely. Where they disagree, \pcr{} relaxes the constraint instead of averaging distinct branches into one.

The forward KL in Equation~\ref{eq:pcr} decomposes into a branch-variance term independent of $q_t^{(h)}$ plus the KL to the mean $\bar q$ of the stopped-gradient successor forecasts.
Its minimizer is therefore the sampled-branch mean $\bar q$, not any single branch.

\subsection{Objective and Deployment}

The full training objective is
\begin{equation}
\loss=\lntp+\lambda\lfut+\mu\lcons+\eta\mathcal{L}_{\mathrm{succ}},
\label{eq:loss}
\end{equation}
where $\lntp$ is the next-token loss on successful demonstrated action tokens.
The success loss $\mathcal{L}_{\mathrm{succ}}$ is the binary cross-entropy, averaged over sampled prefixes, between $v_\psi(\sg[s_t])$ and the episode outcome $R\in\{0,1\}$.
Because $v_\psi$ reads a detached state, success gradients never reach the trunk, and $\eta$ has no effect on mode~A.

Why should forecasting reduce dead ends when \lap{} assigns no value to futures?
Next-token prediction on successful demonstrations determines which actions the policy prefers, while \lap{} and \pcr{} make the boundary state encode which continuations the teacher tends to produce after each choice, including continuations that end in dead ends.
Prefixes whose continuations often hit a dead end are thereby separated from safe ones in $s_t$, and next-token prediction can use this difference.
Failed trajectories supply prefixes and forecast targets but never next-token targets, so the preference itself is learned only from successes.

After training, mode~A deletes every auxiliary module and keeps only the finetuned trunk, so it is served exactly like \react{}-SFT.
Mode~B keeps the success and forecasting heads and reranks $N=4$ short candidate actions.

\section{Experiments}

\begin{table*}[t]
\centering
\small
\begin{tabularx}{\textwidth}{l*{4}{Y}cc}
\specialrule{\heavyrulewidth}{\abovetopsep}{0pt}
\rowcolor{tablegray}& \textbf{$\tau^2$ Air. (50)} & \textbf{$\tau^2$ Ret. (114)} & \textbf{AppWorld (168)} & \textbf{SWE-V (500)} & \multicolumn{2}{c}{\textbf{Avg. $\Delta$}} \\
\rowcolor{tablegray}\textbf{Method} & \textbf{pass@1$\uparrow$} & \textbf{pass@1$\uparrow$} & \textbf{TGC$\uparrow$} & \textbf{resolved$\uparrow$} & \textbf{macro$\uparrow$} & \textbf{task-wt.$\uparrow$} \\
\specialrule{\lightrulewidth}{0pt}{\belowrulesep}
\tablegroup{7}{Single-pass policies}
Qwen3-8B zero-shot$^\dagger$ & 18.4$\pm$2.1 & 22.6$\pm$2.3 & 9.7$\pm$1.4 & 14.2$\pm$1.3 & $-$10.8 & $-$10.3 \\
\react{}-SFT$^\dagger$ & 29.6$\pm$1.8 & 33.3$\pm$1.9 & 21.5$\pm$1.2 & 23.8$\pm$1.1 & 0.0 & 0.0 \\
SFT + teacher continuations & 30.4$\pm$1.7 & 34.0$\pm$1.9 & 22.1$\pm$1.2 & 24.4$\pm$1.1 & $+$0.7 & $+$0.6 \\
PreAct$^\dagger$ & \underline{32.0$\pm$1.7} & 35.3$\pm$1.8 & 19.8$\pm$1.3 & 24.6$\pm$1.0 & $+$0.9 & $+$0.6 \\
Token-\mtp{} control & 31.6$\pm$1.6 & \underline{35.4$\pm$1.7} & \underline{23.4$\pm$1.1} & \underline{25.7$\pm$1.0} & \underline{$+$2.0} & \underline{$+$1.9} \\
\rowcolor{oursrow}\textbf{\foreact{} mode A} & \textbf{43.2{\boldmath$\pm$}1.5} & \textbf{40.5{\boldmath$\pm$}1.4} & \textbf{28.9{\boldmath$\pm$}1.0} & \textbf{29.9{\boldmath$\pm$}0.9} & \textbf{{\boldmath$+$}8.6} & \textbf{{\boldmath$+$}7.0} \\
\midrule
\tablegroup{7}{Search-based policies}
LATS (oracle rollback)$^\dagger$ & \underline{49.2$\pm$1.6} & \underline{51.1$\pm$1.7} & \underline{35.8$\pm$1.4} & \underline{37.5$\pm$1.2} & \underline{$+$16.4} & \underline{$+$14.7} \\
\rowcolor{oursrow}\textbf{\foreact{} mode A + LATS} & \textbf{59.6{\boldmath$\pm$}1.8} & \textbf{62.6{\boldmath$\pm$}1.9} & \textbf{42.6{\boldmath$\pm$}1.5} & \textbf{45.7{\boldmath$\pm$}1.3} & \textbf{{\boldmath$+$}25.6} & \textbf{{\boldmath$+$}23.2} \\
\midrule
\tablegroup{7}{Optional lightweight reranking}
\rowcolor{oursrow}\foreact{} mode B ($N{=}4$) & 45.5$\pm$1.3 & 42.8$\pm$1.4 & 31.0$\pm$0.9 & 31.7$\pm$0.8 & $+$10.7 & $+$8.9 \\
\bottomrule
\end{tabularx}
\caption{Main results, five-seed mean $\pm$ std with $m=3$ trials per seed. Avg.~$\Delta$ is relative to \react{}-SFT as an equal-weight macro-average and as a task-count-weighted average. Methods marked $\dagger$ are reproduced on our shared stack. Bold marks the best and underlining the second best within each multi-row group, and light-green rows mark \foreact{}.}
\label{tab:main}
\end{table*}

\subsection{Experimental Setup}

\paragraph{Benchmarks.}
$\tau^2$-Bench Airline and Retail contain domain policies, dynamic user dialogue, and operations such as cancellation or refund that expose irreversible mistakes~\citep{yao2025taubench,barres2026tau2bench}.
We use commit 4b830a2 and leave out Telecom, where user-side and agent-side failures interleave.
Qwen3-235B-A22B in non-reasoning mode simulates the user for every method.
AppWorld evaluates long API compositions on the test-normal split of $168$ tasks~\citep{trivedi2024appworld}, and SWE-bench Verified measures issue resolution with the official harness~\citep{jimenez2024swebench,openai2024sweverified}, whose documented test defects~\citep{openai2026sweverified} affect all methods equally.
PlanDepth, our controlled suite, varies the required depth $d$, defined as the length of the shortest valid sequence of environment-visible actions under the fully revealed state graph and verified by exhaustive search.
It contains navigation, resource-scheduling, and delayed-dead-end families with $100$ instances per family at each depth $d\in\{2,4,6,8,12,16\}$, except that the delayed-dead-end family starts at $d=4$, so $d=2$ serves as a shallow control.
Deterministic and stochastic variants share goals and action spaces and differ in whether observations reveal random branches.
PlanDepth serves only the depth-conditioned analysis and is excluded from the headline average.

\paragraph{Baselines and controls.}
\react{}-SFT finetunes the backbone on successful demonstrations, which are reward-1 Qwen3-32B rollouts on the training tasks and are shared by all finetuned methods.
Each control removes one alternative explanation for \foreact{}'s gain.
SFT + teacher continuations trains on the same teacher continuations as text under the same token budget, which tests whether the teacher data alone helps.
The deployment-matched Token-\mtp{} control predicts future tokens with heads that are discarded before inference, so its decoding matches \react{}-SFT. It tests whether predicting the future at the surface level suffices.
Past-sketch heads match the auxiliary capacity without future information, and the \textit{w/o} \pcr{} and \textit{w/o} branch-weighting variants isolate the two parts of \pcr{}.
We also report the zero-shot backbone, PreAct, and LATS with $5$ rollouts per node and $40$ expanded nodes. LATS receives oracle rollback via environment snapshots, which simulators permit but deployments do not, so its rows upper-bound deployable performance.

\paragraph{Metrics and averaging.}
We report pass@1 on $\tau^2$-Bench, averaged over $m=3$ trials, Task Goal Completion (TGC) on AppWorld, and the resolution rate on SWE-bench Verified (SWE-V).
Because these metrics differ, the headline gain is their equal-weight macro-average, and we also report the average weighted by task count.
Three behavior metrics are computed from environment-visible actions on $\tau^2$-Bench, pooling Airline and Retail episodes. Churn is the rate of sketch reversals that return without progress, dead-end entry the rate of reaching a state with no valid completion, and irreversible mistakes the rate of failures that contain an action without a rollback operation.

\paragraph{Training and evaluation protocol.}
Each method is finetuned separately on each benchmark from the same Qwen3-8B initialization~\citep{yang2025qwen3}, with the benchmark's sketch map, the same successful demonstrations, and the same budget of update tokens.
\foreact{} uses $H=K=8$, $\lambda=0.3$, $\mu=0.1$, $\eta=0.05$, and two-layer MLP heads over $|\sketches|$ labels.
Every result averages five seeds with $m=3$ rollouts per task and seed, decoded at temperature $0.7$ and top-$p$ $0.95$ on one vLLM stack~\citep{kwon2023pagedattention} with a shared prompt, tool parser, and stopping criteria.
The prespecified $d=2$ comparison uses a paired seed-level $t$-test at significance level $0.05$.
Teacher continuations are drawn only on training prefixes, and training trajectories do not overlap the evaluation instances or their repositories.
All runs use $8$ RTX PRO 6000 GPUs, and each method is evaluated on $12{,}480$ external-benchmark rollouts.

\begin{figure*}[t]
\centering
\includegraphics[width=\textwidth]{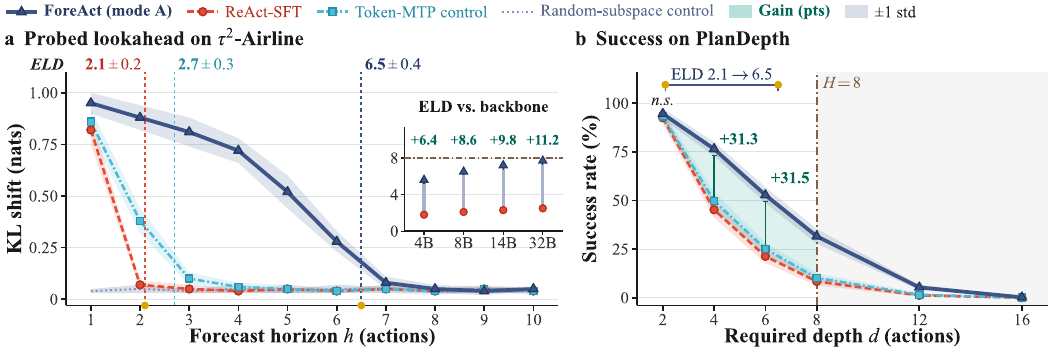}
\caption{Mechanism validation and finite horizon. (a) Probe-induced and random-subspace KL shifts by forecast horizon on $\tau^2$-Airline, averaged over five seeds. Dashed lines mark each policy's \eld{}. The inset compares \eld{} and the success gain of \foreact{} (green) across 4B to 32B backbones. (b) On PlanDepth, the largest gains (green) occur beyond the baseline's measured horizon, and success decays past $H=8$.}
\label{fig:mechanism}
\end{figure*}

\subsection{Main Results}

\paragraph{Single-pass gains.}
Table~\ref{tab:main} shows that \foreact{} mode~A improves every setting, raising macro-average success by $8.6$ points over \react{}-SFT, $4.3\times$ the $2.0$-point gain of the Token-\mtp{} control, whereas SFT on the teacher continuations adds only \distillgain{} points.
The gain is largest on Airline, whose non-refundable fares make cancellations especially costly.

\paragraph{Synergy with search.}
Starting LATS from the mode~A policy raises its macro-average from $43.4\%$ to \combinedavg{}.

\paragraph{Inference cost.}
Mode~A adds no method-specific generation and matches the latency of \react{}-SFT (Table~\ref{tab:efficiency}).
Mode~B adds $4.8\%$ tokens at $1.05\times$ latency for a further $2.1$ points.
\foreact{} pays its cost offline: about $120$ GPU-hours of teacher sampling over 471M tokens and $190$ GPU-hours of finetuning on all four benchmarks.

\begin{table}[t]
\centering
\small
\begin{tabularx}{\columnwidth}{@{\hspace{4pt}}>{\raggedright\arraybackslash}X@{\hspace{8pt}}c@{\hspace{8pt}}c@{\hspace{8pt}}c@{\hspace{4pt}}}
\specialrule{\heavyrulewidth}{\abovetopsep}{0pt}
\rowcolor{tablegray}[4pt][4pt]\textbf{Method} & \textbf{Tokens$\downarrow$} & \textbf{Latency$\downarrow$} & \textbf{Macro$\uparrow$} \\
\specialrule{\lightrulewidth}{0pt}{\belowrulesep}
\tablegroupat{4}{Single-pass deployment}
\react{}-SFT & 0\% & 1.00$\pm$0.02 & 27.1 \\
\rowcolor{oursrow}[4pt][4pt]\textbf{\foreact{} mode A} & \textbf{0\%} & \textbf{1.00{\boldmath$\pm$}0.02} & \textbf{35.6} \\
Token-\mtp{} control & 0\% & 1.00$\pm$0.02 & 29.0 \\
\midrule
\tablegroupat{4}{Optional lightweight reranking}
\rowcolor{oursrow}[4pt][4pt]\foreact{} mode B & $+$4.8\% & 1.05$\pm$0.03 & 37.8 \\
\midrule
\tablegroupat{4}{Search-based inference}
LATS & $+$1720\% & 9.8$\pm$0.8 & 43.4 \\
\rowcolor{oursrow}[4pt][4pt]\foreact{} mode A + LATS & $+$1720\% & 9.8$\pm$0.8 & \textbf{52.6} \\
\bottomrule
\end{tabularx}
\caption{Inference cost. Tokens are method-specific generations beyond base decoding, and latency is relative to \mbox{\react{}-SFT} (mean $\pm$ 95\% CI). Macro is the equal-weight mean of the four metrics in Table~\ref{tab:main}, and differences are computed before rounding.}
\label{tab:efficiency}
\end{table}

\begin{figure*}[t]
\centering
\includegraphics[width=\textwidth]{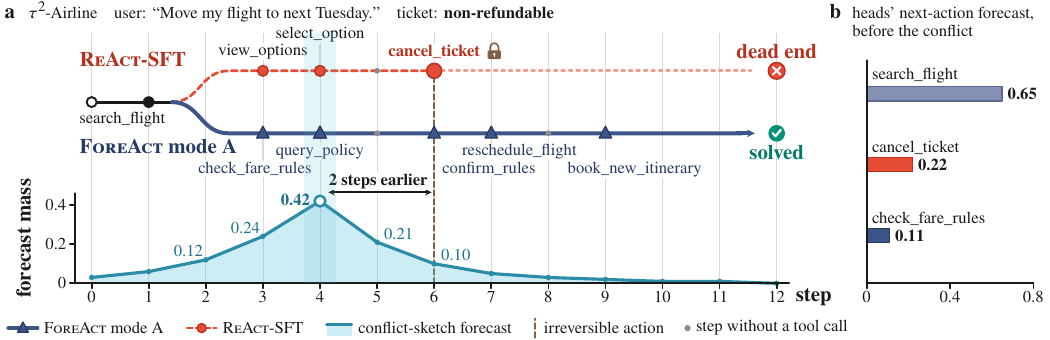}
\caption{Trajectory microscope on $\tau^2$-Airline. (a)~The two policies share the first call and then diverge. Forecast mass is read from the trained heads before their removal and plotted on the shared step axis. It peaks on the constraint-conflict sketch, which signals that the requested change conflicts with the fare rules, two steps before \react{}-SFT cancels the ticket. The lock marks the first action without a rollback operation. (b)~The heads' next-action forecast at the step before the conflict, with each sketch labeled by its tool.}
\label{fig:case}
\end{figure*}

\subsection{Lookahead Analysis}

Repeating the probe after training shows that \foreact{} extends the horizon the policy uses (Figure~\ref{fig:mechanism}a).
\eld{} rises from $2.1$ for \react{}-SFT and $2.7$ for the Token-\mtp{} control to $6.5$ for \foreact{} on $\tau^2$-Airline, and from $2.2$ and $2.8$ to $6.1$ on $\tau^2$-Retail.
The increase is specific to future targets coupled by \pcr{}.
Controls that share the same states and sketch map but lack future targets or \pcr{} stay near \react{}-SFT ($2.3$ and $2.4$), and \eld{} grows with the supervised horizon ($3.2$, $5.1$, and $6.5$ at $H=2$, $4$, and $8$), which information about the current state alone would not produce.

PlanDepth shows where this longer horizon matters.
At $d=2$ every method succeeds on most instances, and mode~A's $2.1$-point gain is not significant ($p=0.15$, $95\%$ CI $[-1.2,5.4]$), but Figure~\ref{fig:mechanism}(b) shows mode~A gaining $31.3$ and $31.5$ points at $d=4$ and $d=6$, beyond the baseline's measured horizon.
\pcr{} adds $0.6$ points on deterministic and $3.2$ on stochastic PlanDepth, where observations reveal random branches.
Figure~\ref{fig:case} follows one episode of the flight-change request that opens the paper.

\begin{table}[t]
\centering
\small
\begin{tabularx}{\columnwidth}{@{\hspace{2pt}}l@{\hspace{4pt}}c@{\hspace{4pt}}Y@{\hspace{4pt}}c@{\hspace{4pt}}c@{\hspace{4pt}}c@{\hspace{2pt}}}
\specialrule{\heavyrulewidth}{\abovetopsep}{0pt}
\rowcolor{tablegray}[2pt][2pt]& \textbf{Macro} & & \multicolumn{3}{@{\hspace{0pt}}c@{\hspace{2pt}}}{\textbf{$\tau^2$-Bench (\%)}} \\
\rowcolor{tablegray}[2pt][2pt]\textbf{Variant} & \textbf{$\Delta\uparrow$} & \textbf{\eld{}$\uparrow$} & \textbf{Churn$\downarrow$} & \textbf{Dead$\downarrow$} & \textbf{Irrev.$\downarrow$} \\
\specialrule{\lightrulewidth}{0pt}{\belowrulesep}
\rowcolor{oursrow}[2pt][2pt]\textbf{Full \foreact{}} & \textbf{{\boldmath$+$}8.6} & \textbf{6.5} & \textbf{4.2} & \textbf{3.4} & \textbf{2.1} \\
\midrule
\multicolumn{6}{@{\hspace{2pt}}l}{\textbf{\textit{Objective ablations}}}\\
-- \textit{w/o} \lap{} and \pcr{} & $+$0.4 & 2.3 & 13.1 & 9.2 & 7.5 \\
-- \textit{w/o} \pcr{} & $-$0.2 & 2.4 & 14.8 & 12.4 & 9.6 \\
-- \textit{w/o} branch weighting & $+$1.7 & 3.5 & 8.7 & 7.1 & 5.3 \\
-- \textit{Repl.} past sketches & $+$0.7 & 2.3 & 12.5 & 9.0 & 7.4 \\
\midrule
\react{}-SFT & 0.0 & 2.1 & 13.8 & 9.7 & 7.9 \\
\bottomrule
\end{tabularx}
\caption{Objective ablations, five-seed point estimates. Macro $\Delta$ is over four settings, \eld{} is on $\tau^2$-Airline, and Dead and Irrev.\ are dead-end and irreversible-mistake rates. \textit{w/o} removes a component, and \textit{Repl.} predicts past sketches.}
\label{tab:ablation}
\end{table}

\begin{table}[t]
\centering
\small
\begin{tabularx}{\columnwidth}{lLLL}
\specialrule{\heavyrulewidth}{\abovetopsep}{0pt}
\rowcolor{tablegray}\textbf{Sweep} & \textbf{Settings} & \textbf{Gain$\uparrow$} & \textbf{\eld{}$\uparrow$} \\
\specialrule{\lightrulewidth}{0pt}{\belowrulesep}
$H$ & 2/4/\textbf{8}/12 & 4.1/7.3/\textbf{8.6}/8.7 & 3.2/5.1/\textbf{6.5}/6.7 \\
$K$ & 1/4/\textbf{8}/16 & 2.4/6.8/\textbf{8.6}/8.8 & 2.8/5.5/\textbf{6.5}/6.6 \\
$\lambda$ & 0.15/\textbf{0.3}/0.6 & 7.2/\textbf{8.6}/7.8 & 5.8/\textbf{6.5}/6.1 \\
$\mu$ & 0.05/\textbf{0.1}/0.2 & 6.8/\textbf{8.6}/7.5 & 5.4/\textbf{6.5}/5.9 \\
\midrule
Size & 4B--32B & 6.4--11.2 & 3.8--5.2 \\
\bottomrule
\end{tabularx}
\caption{Sensitivity and scaling. Gain is the macro $\Delta$ over \react{}-SFT. \eld{} is on $\tau^2$-Airline and, for size, is the lift over \react{}-SFT at the same scale. Bold marks defaults.}
\label{tab:sensitivity}
\end{table}

\subsection{Ablation Studies}

Table~\ref{tab:ablation} shows that \pcr{} carries the gain.
Without it, the macro gain is $-0.2$ points, within the $+0.4$-point noise floor set by removing \lap{} and \pcr{} altogether, and dead-end entry rises to $12.4\%$.
Adjacent boundary states then fit independently sampled branches and encode conflicting commitments to the same future action, pushing churn and dead-end entry above even \react{}-SFT.
Branch weighting matters nearly as much: without it, forecasts become overconfident and the gain falls to $1.7$ points.
Its effect extends to the deterministic AppWorld and SWE-bench Verified settings, where continuations differ only in the teacher's actions. There, removing branch weighting leaves $1.1$ and $0.9$ of the $7.4$ and $6.1$ points.
Of the four ways \foreact{} departs from earlier future-prediction objectives, removing \pcr{} costs the most, $8.8$ points, followed by surface-token targets at $6.6$, a single continuation at $6.2$, and coarser operation-level sketches at $4.4$.

Teacher data, extra supervision, and hand-designed labels do not account for the gain.
\textit{(i) Data and capacity.} Predicting past sketches from the same prefixes, failures included, with matched head capacity gains \distillgain{} points, no more than SFT on the same continuations.
\textit{(ii) Target structure.} Averaged over $\tau^2$-Airline and Retail, a trunk-updating outcome loss trained on the same successful and failed trajectories gains $1.4$ points against $10.4$ for \foreact{}. On the same two domains, a future-summary control that predicts an unordered bag of sketches from one continuation without \pcr{} gains $3.1$ and $1.8$ points against $13.6$ and $7.2$.
\textit{(iii) Label design.} A schema-only sketch map that keeps the tool type and first argument but drops the distinction between reversible and irreversible operations differs from ours on $3$ of $41$ Airline and $4$ of $58$ Retail labels and retains $94\%$ of the gain, with $3.8\%$ dead-end entry.

Better forecasts go with fewer dead ends.
At stochastic branch points, removing branch weighting raises sketch negative log-likelihood by $0.34$ and calibration error by $0.12$, and removing \pcr{} raises them by $0.58$ and $0.19$. Dead-end entry rises accordingly, from $3.4\%$ to $7.1\%$ and $12.4\%$.
Within mode~A, the dead-end mass read from the trained heads before the first irreversible action separates episodes by outcome, with dead-end rates of $7.8\%$, $1.9\%$, and $0.5\%$ from the highest to the lowest tercile and an AUROC of $0.83$, and reranking on it alone recovers \forecastonlygain{} of mode~B's $2.1$ points.

\subsection{Sensitivity and Scaling}

Table~\ref{tab:sensitivity} shows that task gain and \eld{} move together across every sweep.
Both saturate at $H=K=8$.
Halving or doubling $\lambda$ or $\mu$ keeps the gain at $6.8$ points or more.

The benefit grows with model scale.
From 4B to 32B parameters, \foreact{}'s success gain over \react{}-SFT rises from $6.4$ to $11.2$ points (Figure~\ref{fig:mechanism}a, inset), and 4B \foreact{} ($5.6$ actions) looks farther ahead than 32B \react{}-SFT ($2.5$).

\section{Limitations and Impact}

An audit of $200$ external failures shows what limits the method.
Horizon overflow, where the first irreversible action precedes the failure by more than $H$ visible actions, accounts for $42\%$ of them. Execution errors account for $26\%$, sketch aliasing, where $\zeta$ merges actions with different effects, for $18\%$, and teacher-support failures, where no sampled continuation supplies a valid target, for $14\%$.
As longer action chains magnify irreversible errors, \foreact{} should still be paired with permission checks and rollback.

\section{Conclusion}

Action myopia arises because the one-step objective of autoregressive agents does not ask their states to represent what comes after the next action.
\foreact{} supplies this signal during training by supervising action-boundary states with branch-consistent forecasts of future action sketches, and then removes the forecasting heads.
Across four separately finetuned settings, this improves task success without changing how the agent is served.
On $\tau^2$-Bench, it reduces irreversible mistakes and extends the probed lookahead beyond what model scale provides.
Adaptive horizons and self-generated continuations could extend it further.

\section*{Acknowledgments}
We thank Runhao Zhao, Qinghua Zhao, and Haoyang Wu for their valuable guidance and insightful feedback throughout this work, which greatly improved this paper.

\bibliography{ForeAct_AAAI2027}

\clearpage
\appendix
\setcounter{secnumdepth}{2}
\renewcommand{\thesection}{\Alph{section}}
\renewcommand{\thesubsection}{\thesection.\arabic{subsection}}
\setcounter{table}{0}\renewcommand{\thetable}{S\arabic{table}}
\setcounter{figure}{0}\renewcommand{\thefigure}{S\arabic{figure}}
\setcounter{equation}{0}\renewcommand{\theequation}{S\arabic{equation}}
\renewcommand{\thealgorithm}{S\arabic{algorithm}}
\section*{Appendix}

This appendix provides the schema-level constructions, derivations, training and evaluation protocols, probe controls, per-setting ablations, and failure-audit criteria supporting the main text.
It follows the narrative order of the main text.
Sections~\ref{sec:sketch} to~\ref{sec:pseudocode} complete the method with the sketch maps, the forward-KL proof behind \pcr{}, and the full training procedure.
Sections~\ref{sec:plandepth} and~\ref{sec:protocol} complete the experimental setup with PlanDepth depth certification and the shared protocol across the four external benchmarks.
Sections~\ref{sec:modeb} to~\ref{sec:ablation} extend the analysis with mode~B signal decomposition, \eld{} probe controls, per-setting ablations, and offline supervision costs.
Section~\ref{sec:failure} documents the blind failure audit and the selection rule for Figure~\ref{fig:case}.

\section{Sketch Maps}
\label{sec:sketch}

This section specifies how each benchmark action schema maps deterministically to a compact sketch vocabulary $\sketches$ and contracts to the label counts in the main text.

\subsection{Schema-Based Construction}
As summarized in the Method section, $\zeta:\actions\rightarrow\sketches$ maps every environment-visible action to a semantic label before training begins.
Once a benchmark action schema is fixed, the mapping is deterministic.
We build the maps strictly from the static action schemas of $\tau^2$-Bench commit 4b830a2, AppWorld v1.0.4, and SWE-bench v1.1.0.
No evaluation trajectory or outcome enters construction.
Each map is frozen before any validation or test rollout is inspected.

Two boundary rules govern abstraction across benchmarks.
First, literal argument values and field ordering are stripped while the tool or operation type and its primary argument slot are kept.
Second, rare combinations with identical environment effects are merged, whereas combinations that differ in reversibility or policy consequences stay separate.
Table~\ref{tab:sketch-examples} illustrates these mappings across all four settings, including field-order invariance and the split between fare queries and non-reversible cancellations in the running flight-change example.

\begin{table}[t]
\centering
\small
\setlength{\tabcolsep}{4.5pt}
\begin{tabularx}{\columnwidth}{>{\raggedright\arraybackslash}p{0.48\columnwidth}L}
\tabtop
\rowcolor{tablegray}\textbf{Raw action} & \textbf{Sketch} \\
\tabmid
\tablegroup{2}{$\tau^2$-Airline}
search\_flight(route, date) & \textit{search\_flight:route} \\
same call, fields reordered & \textit{search\_flight:route} \\
check\_fare\_rules(ticket) & \textit{policy\_query:fare} \\
cancel\_ticket(ticket) & \textit{irreversible:cancel} \\
\midrule
\tablegroup{2}{$\tau^2$-Retail}
search\_product(query) & \textit{search\_product:item} \\
check\_return\_policy(order) & \textit{policy\_query:return} \\
refund\_order(order) & \textit{irreversible:refund} \\
\midrule
\tablegroup{2}{AppWorld}
calendar.search\_events(query) & \textit{calendar.search:event} \\
calendar.delete\_event(event) & \textit{calendar.irreversible:delete} \\
\midrule
\tablegroup{2}{SWE-bench Verified}
apply\_patch component & \textit{edit:component} \\
pytest test\_target & \textit{test:component} \\
\bottomrule
\end{tabularx}
\caption{Representative sketch mappings across the four benchmarks, stripping literals and field order while preserving action type, argument class, and reversibility.}
\label{tab:sketch-examples}
\end{table}

\subsection{Label-Space Contraction}
Pairing each operation with its declared primary argument classes keeps $\sketches$ far smaller than the full Cartesian product of tools and slots, as summarized in Table~\ref{tab:sketch-space}.

\begin{table}[t]
\centering
\small
\setlength{\tabcolsep}{4pt}
\begin{tabularx}{\columnwidth}{lLcc}
\tabtop
\rowcolor{tablegray}\textbf{Setting} & \textbf{Source schema} & \textbf{Retained} & \textbf{Merged $|\sketches|$} \\
\tabmid
$\tau^2$-Airline & $13$ tools ($1$--$8$ classes) & $62$ & $41$ \\
$\tau^2$-Retail & $14$ tools & $88$ & $58$ \\
AppWorld & $457$ APIs (reachable) & $195$ & $132$ \\
SWE-V & four ops $\times\,35 + 5$ & $140 + 5$ & $96$ \\
\bottomrule
\end{tabularx}
\caption{Schema-to-sketch contraction across benchmarks. SWE-V pairs inspect, search, edit, and test operations over $35$ component classes plus $5$ component-free operations.}
\label{tab:sketch-space}
\end{table}

The contraction reflects each benchmark's action structure.
On $\tau^2$-Airline and $\tau^2$-Retail, pairing domain tools only with their declared primary-argument classes eliminates unused slot combinations before equivalent calls merge.
On AppWorld, restricting the $457$ APIs to those reachable from training tasks and distinguishable by decision class and merging read-only pagination variants leaves $195$ combinations.
On SWE-bench Verified, the inspect, search, edit, and test operations over $35$ component classes combine with $5$ component-free labels and merge into $96$ labels.

\section{Forward KL Under Sampled Branches}
\label{sec:derivation}

Having fixed $\sketches$, we prove the forward-KL identity after Equation~(\ref{eq:pcr}) and show why \pcr{} targets the sampled-branch mean instead of one branch.

Fix a decision context at boundary state $s_t$ and a forecast horizon $h\geq 2$.
Group the minibatch terms of Equation~(\ref{eq:pcr}) that share this context and differ solely in the valid continuation index $k\in\mathcal{K}_{t,h}$.
Write
\begin{equation}
\begin{aligned}
p_k &:= \sg\!\left[q_\phi^{(h-1)}(\cdot\mid s_{t+1}^{(k)})\right], \qquad k\in\mathcal{K}_{t,h}, \\
q &:= q_t^{(h)}, \qquad \bar q := \mathbb{E}_{k}[p_k],
\end{aligned}
\label{eq:setup}
\end{equation}
where $\mathbb{E}_k[\cdot]=|\mathcal{K}_{t,h}|^{-1}\sum_{k\in\mathcal{K}_{t,h}}[\cdot]$ is the empirical average over valid continuations at horizon $h$.
The expected forward KL decomposes as
\begin{equation}
\mathbb{E}_{k}\!\left[\mathrm{KL}(p_k\|q)\right]
= {\underbrace{H(\bar q)-\mathbb{E}_{k}[H(p_k)]}_{\text{independent of }q}}
+ \mathrm{KL}(\bar q\|q),
\label{eq:kl-decomposition}
\end{equation}
where $H(p)=-\sum_{z\in\sketches}p(z)\log p(z)$ is the Shannon entropy.

Expanding the KL definition and exchanging the finite sums over $k\in\mathcal{K}_{t,h}$ and $z\in\sketches$ yields
\begin{align*}
\mathbb{E}_{k}\!\left[\mathrm{KL}(p_k\|q)\right]
&= \mathbb{E}_{k}\!\left[\sum_{z\in\sketches} p_k(z)\log\frac{p_k(z)}{q(z)}\right] \\
&= -\mathbb{E}_{k}[H(p_k)] - \sum_{z\in\sketches}\bar q(z)\log q(z) \\
&= H(\bar q) - \mathbb{E}_{k}[H(p_k)]
   + \sum_{z\in\sketches}\bar q(z)\log\frac{\bar q(z)}{q(z)},
\end{align*}
which recovers Equation~(\ref{eq:kl-decomposition}) after adding and subtracting $H(\bar q)=-\sum_{z\in\sketches}\bar q(z)\log\bar q(z)$.
Under the empirical joint distribution $P(k,z)=P(k)\,p_k(z)$ with uniform $P(k)=|\mathcal{K}_{t,h}|^{-1}$, the $q$-independent term equals the mutual information $I(k;z)\geq 0$, capturing branch disagreement.

Equation~(\ref{eq:kl-decomposition}) yields two direct consequences for \pcr{}.
First, since $\mathrm{KL}(\bar q\|q)\geq 0$ with equality if and only if $q=\bar q$, the unique minimizer over $q$ is the sampled-branch mean $\bar q$ whenever the head can represent it.
Forward KL thus averages stopped-gradient successor forecasts instead of committing to a single branch.
Second, any positive branch weight $\alpha_t^{(h)}$ rescales the objective without moving this minimizer, whereas $\alpha_t^{(h)}=0$ removes the consistency constraint.

\section{Training and Deployment Procedure}
\label{sec:pseudocode}

\begin{table*}[t]
\centering
\small
\setlength{\tabcolsep}{4pt}
\begin{tabularx}{\textwidth}{>{\raggedright\arraybackslash}p{0.14\textwidth}L>{\centering\arraybackslash}p{4pt}>{\raggedright\arraybackslash}p{0.145\textwidth}L}
\tabtop
\rowcolor{tablegray}\textbf{Training} & \textbf{Setting} & & \textbf{Data and eval.} & \textbf{Setting} \\
\tabmid
Models & Qwen3-8B policy, Qwen3-32B teacher & & Valid continuations & $\geq h$ parseable visible actions ($8.4\%$ filtered, median $|\mathcal{K}_{t,h}|=6$) \\
Hardware & $8\times$ RTX PRO 6000 GPUs & & Seeds & Eval.\ $42$--$46$, env.\ $100$--$104$, teacher $200$--$207$ \\
Heads and loss & $H=K=8$, $\lambda=0.3$, $\mu=0.1$, $\eta=0.05$, two-layer MLP ($4096\to 1024\to|\sketches|$) & & Inference context & $8{,}192$ tokens, middle truncation of observation history on overflow \\
Training context & $8{,}192$ tokens, system prompt plus last $6{,}000$ & & Decoding & vLLM, temp.\ $0.7$, top-$p$ $0.95$, shared prompt, parser, and KV-cache \\
Batch & $256$ sequences, microbatch size $2$/GPU, $16$ accum.\ steps & & $\tau^2$ harness & Commit 4b830a2, Qwen3-235B-A22B non-reasoning user simulator \\
Optimizer & AdamW, $\beta_1=0.9$, $\beta_2=0.95$, decay $0.1$, clip $1.0$ & & Loop guard & Termination after three identical actions for every method \\
Learning rate & Peak $10^{-5}$, $3\%$ warmup, cosine decay & & Teacher sampling & $471$M tokens across $13{,}100$ prefixes ($K=8$), about $120$ GPU-hours \\
Compute & About $190$ GPU-hours/8B run, $30{,}000$ total ($157.5$ runs) & & External rollouts & $12{,}480$ ($832$ tasks $\times\,5$ seeds $\times\,3$ trials) \\
\bottomrule
\end{tabularx}
\caption{Shared training, teacher-sampling, and evaluation configuration across methods (per-benchmark budgets in Table~\ref{tab:budgets}).}
\label{tab:repro}
\end{table*}

\begin{algorithm}[t]
\caption{\foreact{} training and deployment procedure}
\label{alg:foreact}
\begin{algorithmic}[1]
\REQUIRE policy $\pi_\theta$, teacher $T$, map $\zeta$, $H$, $K$
\ENSURE deployed policy in mode~A or mode~B
\STATE \textbf{Stage 1: Offline target construction}
\STATE Collect successes and failures with outcome $R\in\{0,1\}$
\STATE Sample prefix states $s_t$ after executed actions $a_t$
\FOR{each sampled prefix $s_t$}
  \STATE Draw $K$ teacher continuations truncated at $H$ actions
  \FOR{$h=1$ to $H$}
    \STATE $\mathcal{K}_{t,h}\gets$ continuations with a valid $h$th action
    \STATE $m_{t,h}\gets\mathbf{1}[|\mathcal{K}_{t,h}|>0]$
    \STATE If $m_{t,h}=1$, build $\hat p_t^{(h)}$ from $\{\zeta(a_{t+h}^{(k)}):k\in\mathcal{K}_{t,h}\}$
  \ENDFOR
\ENDFOR
\STATE \textbf{Stage 2: Multi-horizon training}
\STATE Attach forecasting heads $q_\phi^{(1:H)}$ and detached head $v_\psi$
\FOR{each update step $u$}
  \STATE Set $\mathcal{H}(u)$: $\{1,2\}\to\{1,\ldots,4\}\to\{1,\ldots,H\}$
  \STATE Set curriculum gate $w_h\gets\mathbf{1}[h\in\mathcal{H}(u)]$
  \STATE Compute $\lntp$ on successful action tokens
  \STATE Compute $\lfut$ on pairs with $m_{t,h}=1$ and $w_h=1$
  \STATE Compute $\lcons$ on valid $h\geq 2$ with $\alpha_t^{(h)}$
  \STATE Compute $\mathcal{L}_{\mathrm{succ}}=\mathrm{BCE}(v_\psi(\sg[s_t]),R)$
  \STATE Update $\theta,\phi,\psi$ on $\lntp+\lambda\lfut+\mu\lcons+\eta\mathcal{L}_{\mathrm{succ}}$
\ENDFOR
\STATE \textbf{Stage 3: Deployment}
\STATE Mode~A: drop $q_\phi^{(1:H)}$ and $v_\psi$, serve base decoder
\STATE Mode~B: keep $v_\psi$ and $q_\phi^{(1:H)}$, rerank $N=4$ candidates
\end{algorithmic}
\end{algorithm}

Combining the frozen sketch maps of Section~\ref{sec:sketch} and the consistency objective of Section~\ref{sec:derivation}, Algorithm~\ref{alg:foreact} lays out the complete offline target construction, multi-horizon training loop, and two deployment modes.

Algorithm~\ref{alg:foreact} specifies three implementation details beyond Equations~(\ref{eq:target}) to~(\ref{eq:loss}).
During offline target construction, the validity indicator $m_{t,h}=\mathbf{1}[|\mathcal{K}_{t,h}|>0]$ masks every prefix--horizon pair where fewer than $h$ valid future actions survive continuation filtering.
During training, the update-step active set $\mathcal{H}(u)$ implements the curriculum gate $w_h=\mathbf{1}[h\in\mathcal{H}(u)]$ from Equation~(\ref{eq:lap}), widening at $25\%$ and $60\%$ of total updates.
Trajectory routing also separates across objectives so that $\lntp$ acts solely on successful demonstrated action tokens, whereas sampled prefixes from both successful and failed trajectories feed $\lfut$, $\lcons$, and $\mathcal{L}_{\mathrm{succ}}$.
At deployment, mode~A strips all auxiliary heads to serve the unchanged decoder, while mode~B retains $v_\psi$ and $q_\phi^{(1:H)}$ to rerank $N=4$ short candidates using the two signals that Section~\ref{sec:modeb} analyzes in detail.

\section{PlanDepth Suite}
\label{sec:plandepth}

Turning from the method to the experimental setup, this section documents how PlanDepth certifies exact required lookahead depth $d$, injects stochastic branch observations, and accounts for its $51{,}000$ rollouts per method.

Each PlanDepth instance specifies a designated decision state, a goal predicate, and an action space of $12$ to $25$ actions.
Under the fully revealed state graph, required depth $d$ is the length of the shortest valid sequence of environment-visible actions from that state to the goal.
Exhaustive graph search accepts a generated candidate only when a valid completion of length $d$ exists and no shorter completion exists, rejecting $78.4\%$ of candidates.
For the delayed-dead-end family, the verifier further requires a locally plausible first action that enters a delayed dead end.

The suite covers six certified depths ($2, 4, 6, 8, 12,$ and $16$) with $100$ instances per family and depth across the navigation, resource-scheduling, and delayed-dead-end families.
In the delayed-dead-end family, the irreversible action sits at offset $\lfloor d/2\rfloor$ while the contradiction appears two actions later, requiring $\lfloor d/2\rfloor+2\leq d$.
The family therefore starts at $d=4$, leaving $d=2$ populated by the other two families as the shallow control.
Deterministic and stochastic variants share goals, action schemas, and certified depth labels.
To test branch sensitivity, the stochastic variant injects branch observations with probability $0.30$ at the distinct offsets among $\max(1,\lfloor d/4\rfloor)$, $\lfloor d/2\rfloor$, and $\lfloor 3d/4\rfloor$, which collapse to a single branch point at $d=2$.

Each success rate in Figure~\ref{fig:mechanism}(b) averages five seeds with $m=3$ trials per instance.
Each variant produces $3{,}000$ trajectories at $d=2$ and $4{,}500$ at each deeper level, totaling $51{,}000$ rollouts across both variants.

\section{Experimental Protocol}
\label{sec:protocol}

Beyond PlanDepth, this section records the shared training configuration, compute and teacher-data accounting, baseline serving parity, and metric definitions governing the four external benchmarks in Tables~\ref{tab:main} to~\ref{tab:sensitivity}.

\begin{table}[t]
\centering
\small
\setlength{\tabcolsep}{3.5pt}
\begin{tabularx}{\columnwidth}{Lcccc}
\tabtop
\rowcolor{tablegray}\textbf{Setting} & \textbf{Tokens} & \textbf{Steps} & \textbf{Prefixes} & \textbf{Tasks} \\
\tabmid
$\tau^2$-Airline & $120$M & $57$ & $1{,}500$ & $50$ \\
$\tau^2$-Retail & $280$M & $134$ & $3{,}200$ & $114$ \\
AppWorld & $450$M & $215$ & $2{,}400$ & $168$ \\
SWE-V & $520$M & $248$ & $6{,}000$ & $500$ \\
\midrule
Total & -- & -- & $13{,}100$ & $832$ \\
\bottomrule
\end{tabularx}
\caption{Per-benchmark training budgets and task counts. Update tokens match across methods, steps count $256\times 8{,}192$-token updates, and sampled prefixes span $20$--$30\%$ of eligible training prefixes.}
\label{tab:budgets}
\end{table}

\subsection{Configuration, Compute, and Rollout Accounting}
Table~\ref{tab:repro} lists the hyperparameters and serving rules held fixed across methods, while Table~\ref{tab:budgets} separates the per-benchmark training budgets and task counts.
Reporting both matched update tokens and full-context optimizer steps of $256\times 8{,}192$ tokens allows comparisons at equal compute or equal demonstrations.

The $157.5$ 8B-equivalent runs in Table~\ref{tab:repro} comprise $45$ runs for nine variants across five seeds, $50$ runs for the four sweeps in Table~\ref{tab:sensitivity}, and $62.5$ size-weighted runs for the 4B, 14B, and 32B backbones.
Each teacher continuation averages about $4{,}000$ prompt tokens and $500$ completion tokens.
Because prompt tokens are counted per continuation, the $471$M total is an upper bound on processed tokens.
PlanDepth ($51{,}000$ rollouts) and the \eld{} probe pool are tracked separately from the $12{,}480$ external-benchmark rollouts and never enter the headline average.

\subsection{Baselines, Controls, and Data Separation}
Every deployed comparator runs under the shared prompt, tool parser, KV-cache policy, serving budget, and three-repeat loop guard in Table~\ref{tab:repro}.
\react{}-SFT uses the identical decoder as mode~A, while the Token-\mtp{} control discards its auxiliary heads and uses no masked future positions at inference to match single-pass serving.
PreAct operates within the same serving budget.
For search-based inference, LATS expands $40$ nodes to depth $6$ with $5$ rollouts per node, and \mbox{\foreact{}} mode~A + LATS replaces only the base policy.

Strict train--test isolation holds across all benchmarks.
Training trajectories never overlap evaluation instances or their repositories.
Teacher continuations come solely from training prefixes at action boundaries directly after high-entropy observations.

\subsection{Behavior Metrics and Forecast Calibration}
The three behavior metrics in Table~\ref{tab:ablation} are episode-level rates on $\tau^2$-Bench over all evaluated episodes of a method, domain, and seed.
An episode counts toward churn when its executed sketch sequence returns to an earlier sketch and later resumes the abandoned sketch with no visible progress in between.
It counts toward dead-end entry when the state evaluator first detects a state with no valid completion, and toward irreversible mistakes when a failed episode executes an action that cannot be rolled back.
Private reasoning text is stripped before labeling, repeated events within one episode count once, and Airline and Retail episodes are pooled per seed before averaging across the five seeds.

To evaluate forecast quality behind the calibration deltas in the Ablation Studies section, measurement runs over valid $(t,h)$ pairs at stochastic branch points of the held-out split.
Sketch negative log-likelihood averages $-\log q_t^{(h)}(z_{t+h}\mid s_t)$ across those pairs.
For calibration error, each pair contributes its top-sketch confidence and binary correctness to $B=10$ equal-mass bins $\mathcal{B}_b$:
\begin{equation}
\mathrm{CalErr}=\sum_{b=1}^{B}\frac{|\mathcal{B}_b|}{n}
\left|\operatorname{acc}(\mathcal{B}_b)-\operatorname{conf}(\mathcal{B}_b)\right|.
\end{equation}
Every ablation delta subtracts full mode~A over an identical set of valid pairs, removing sample-composition variance.

\section{Mode B Signal Decomposition}
\label{sec:modeb}

\begin{figure*}[t]
\centering
\includegraphics[width=\textwidth]{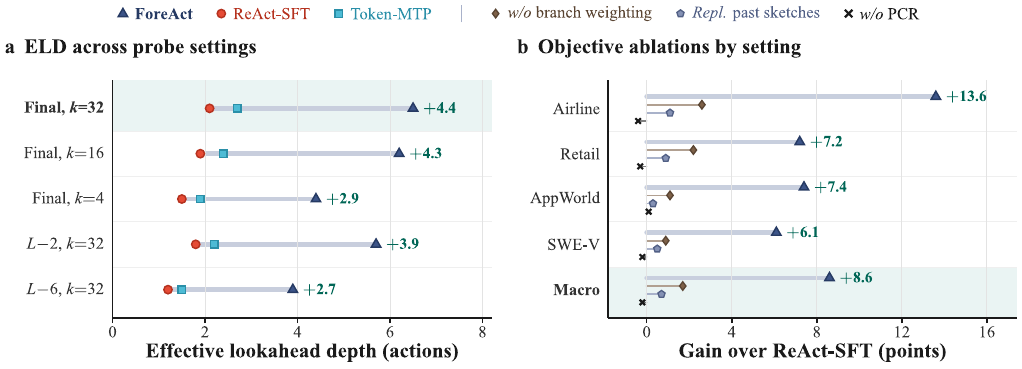}
\caption{\eld{} probe controls and per-setting objective ablations. (a)~\eld{} across five probe layer and rank settings on $\tau^2$-Airline, with the shaded top row marking the primary setting (final layer, $k=32$). (b)~Five-seed mean success gain over \react{}-SFT per benchmark and macro average (shaded bottom row), shown on separate vertical lanes per row for clarity near zero. Green numbers give the lift of \foreact{} over \react{}-SFT in both panels.}
\label{fig:controls}
\end{figure*}

Under the shared serving protocol above, this section isolates how much of mode~B's $2.1$-point macro-average lift over mode~A in Table~\ref{tab:main} comes from the detached success head versus the forecasting heads.

Mode~B scores each of $N=4$ short candidate actions with two signals retained after training.
The first is the detached success estimate $v_\psi(s_t)$, and the second is dead-end forecast mass, defined as the total probability mass that the forecasting heads $q_\phi^{(1:H)}$ assign to the dead-end sketch family.
To separate their contributions, we disable one scoring signal at a time while holding the $N=4$ candidates, decoding parameters, and serving stack fixed.

\begin{table}[t]
\centering
\small
\setlength{\tabcolsep}{4pt}
\begin{tabularx}{\columnwidth}{Lccc}
\tabtop
\rowcolor{tablegray}\textbf{Mode B variant} & \textbf{$v_\psi$} & \textbf{Dead-end} & \textbf{$\Delta$ mode~A\,$\uparrow$} \\
\tabmid
Success head only & On & Off & $+$0.8 \\
Forecast mass only & Off & On & $+$1.2 \\
\rowcolor{oursrow}\textbf{Full \foreact{} mode B} & \textbf{On} & \textbf{On} & \textbf{{\boldmath$+$}2.1} \\
\bottomrule
\end{tabularx}
\caption{Mode~B reranking decomposition ($N=4$) across success head $v_\psi$ and dead-end forecast mass at fixed serving.}
\label{tab:modeb}
\end{table}

Table~\ref{tab:modeb} shows that dead-end forecast mass supplies the larger standalone share, adding $1.2$ points compared with $0.8$ points from the detached success head alone.
Using both signals together yields $2.1$ points at the $+4.8\%$ token and $1.05\times$ latency overhead in Table~\ref{tab:efficiency}, confirming that outcome scoring and dead-end forecasting combine nearly additively on the same candidate pool.

\begin{figure*}[t]
\centering
\includegraphics[width=\textwidth]{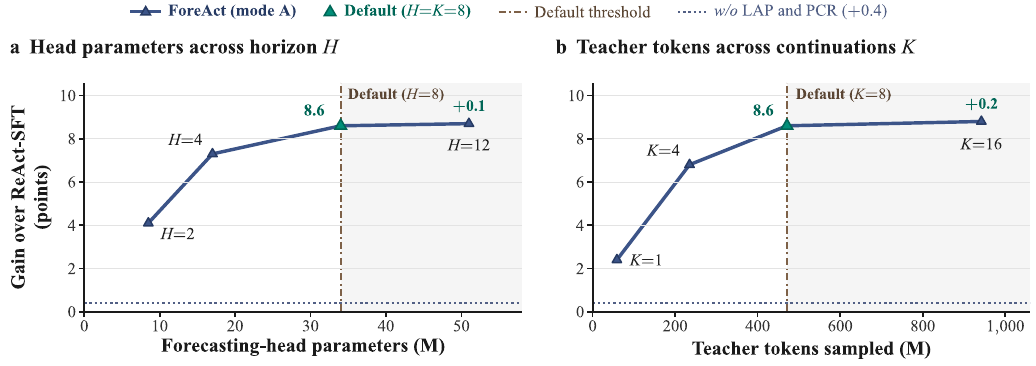}
\caption{Offline supervision cost versus macro-average gain over \react{}-SFT, using gains from Table~\ref{tab:sensitivity}. (a)~Forecasting-head parameters across horizon $H\in\{2,4,8,12\}$. (b)~Teacher-sampling tokens across continuations $K\in\{1,4,8,16\}$. Dash-dot lines mark the defaults $H=K=8$ (green triangles), shaded zones indicate diminishing returns, and dotted lines mark the $+0.4$-point shift from removing \lap{} and \pcr{} (Table~\ref{tab:ablation}).}
\label{fig:cost}
\end{figure*}

\section{ELD Probe}
\label{sec:eld}

To verify the lookahead measurements in Figure~\ref{fig:mechanism}(a), this section details the \eld{} probe dataset, the subspace-removal intervention, and the layer, rank, permutation, and random-subspace controls.

\subsection{Probe Data}
For each horizon $h$, a linear probe maps the action-boundary state $s_t$ to the future sketch $\zeta(a_{t+h})$.
After training completes, each analyzed policy rolls out $4{,}200$ episodes on $\tau^2$-Airline training tasks.
These probe tasks are disjoint from both the $50$ evaluation tasks and the prefixes used to build training forecast targets.
The rollouts yield $50{,}000$ boundary states, which we split independently per seed before fitting any probe into $45{,}000$ fitting states and $5{,}000$ validation states.
Interventions then run on $600$ additional episodes drawn from the same training tasks, and the $\tau^2$-Retail measurement in the main text follows the same protocol.

\subsection{Intervention and Crossing Rule}
Let $L$ denote the final transformer layer of the policy backbone.
In the primary setting, we fit a rank-$k=32$ linear probe at layer $L$ for horizon $h$ and seed $r$, yielding a rank-$k$ subspace $U_h^{(r)}$.
We remove $U_h^{(r)}$ from $s_t$, append the real environment observation $o_t$, rerun the policy readout, and measure the shift in the next-action distribution:
\begin{equation}
D(U;s_t)=\mathrm{KL}\bigl(
\pi_\theta(\cdot\mid s_t,o_t)\,\|\,
\pi_\theta(\cdot\mid s_t\setminus U,o_t)\bigr).
\end{equation}
Removing an equal-rank random subspace $U_{\mathrm{rand}}^{(r)}$ from the same states supplies a capacity-matched control.
Averaging this difference across the intervention state set $\mathcal{S}$ defines the probe-minus-random gap
\begin{equation}
\Delta_h^{(r)}=\frac{1}{|\mathcal{S}|}\sum_{s_t\in\mathcal{S}}
\left[D(U_h^{(r)};s_t)-D(U_{\mathrm{rand}}^{(r)};s_t)\right].
\label{eq:delta}
\end{equation}

The \eld{} of seed $r$ is the first positive-to-non-positive crossing of $\Delta_h^{(r)}$.
When $\Delta_h^{(r)}>0$ and $\Delta_{h+1}^{(r)}\leq 0$, linear interpolation gives
\begin{equation}
\eld^{(r)}=h+\frac{\Delta_h^{(r)}}{\Delta_h^{(r)}-\Delta_{h+1}^{(r)}},
\end{equation}
with $\eld^{(r)}=0$ whenever $\Delta_1^{(r)}\leq 0$.
If $\Delta_h^{(r)}$ remains positive through $h=10$, the crossing is right-censored at $10$.
The reported \eld{} averages $\eld^{(r)}$ across five seeds instead of taking the crossing of the mean curve.

\subsection{Layer, Rank, and Null Controls}
Figure~\ref{fig:controls}(a) repeats Equation~(\ref{eq:delta}) at earlier transformer layers $L-6$ and $L-2$ with rank $k=32$, and at reduced ranks $k=4$ and $k=16$ in layer $L$, without retuning on task success.
Across all five configurations, the ordering \react{}-SFT $<$ Token-\mtp{} $<$ \foreact{} holds unchanged while \foreact{} stays at least $2.7$ actions ahead of \react{}-SFT.
A paired $t$-test of $\Delta_h^{(r)}>0$ across seeds with Holm correction at familywise level $0.05$ yields an adjusted $p<0.001$ at the \foreact{} crossing in every setting.

Two null controls confirm that the probe measures future-action information instead of representation capacity or label marginals.
Permuting sketch labels within each horizon while preserving the class marginal drops probe accuracy to chance and removes statistical significance from the intervention gap ($p=0.82$).
Removing the equal-rank random subspace shifts the next-action distribution by only about $0.05$ nats for every policy, a small and uniform control floor.
The 4B to 32B backbone sweep in Figure~\ref{fig:mechanism}(a) constructs its probe datasets and interventions in the same way for each backbone, from the smallest to the largest.

\section{Ablations and Sensitivity}
\label{sec:ablation}

Extending the macro-average ablations and hyperparameter sweeps in Tables~\ref{tab:ablation} and~\ref{tab:sensitivity}, this section disaggregates objective ablations by benchmark and quantifies how the offline overhead grows with $H$ and $K$.

\subsection{Per-Setting Objective Ablations}
Figure~\ref{fig:controls}(b) disaggregates the macro-average ablations of Table~\ref{tab:ablation} across all four external benchmarks.
The aggregate ordering holds in every individual setting, confirming that no single domain drives the average.
Removing \pcr{} leaves zero net gain on every benchmark, whereas removing branch weighting or replacing future targets with past sketches retains at most about a third of full \foreact{}'s lift.
Both consistency regularization and branch weighting are therefore necessary, both in stochastic dialogue with simulated users ($\tau^2$-Bench) and in deterministic environments (AppWorld and SWE-bench Verified).

\subsection{Offline Cost of $H$ and $K$}
Figure~\ref{fig:cost} pairs the macro-average gains from Table~\ref{tab:sensitivity} with the offline training overhead of scaling $H$ and $K$.
Across $H=2$, $4$, $8$, and $12$, the forecasting heads add $8.5$M, $17.0$M, $34.0$M, and $51.0$M parameters, representing $0.11\%$ to $0.63\%$ of the $8.2$B backbone.
Across $K=1$, $4$, $8$, and $16$, teacher sampling processes $59$M, $235$M, $471$M, and $942$M tokens.
Extending past the defaults adds $0.1$ points at $H=12$ and $0.2$ at $K=16$, both below the $0.4$-point change from removing \lap{} and \pcr{} in Table~\ref{tab:ablation}, while $K=16$ doubles teacher-sampling cost.
The defaults $H=K=8$ thus sit at the saturation knee.
Because mode~A strips every head before serving, none of these choices changes deployment cost.

\section{Failure Audit and Episode Selection}
\label{sec:failure}

Finally, this section documents the annotation protocol behind the $200$-episode failure audit and the rule that selected the episode shown in Figure~\ref{fig:case}.

\begin{table}[t]
\centering
\small
\setlength{\tabcolsep}{3.5pt}
\begin{tabularx}{\columnwidth}{lLcc}
\tabtop
\rowcolor{tablegray}\textbf{Category} & \textbf{Operational criterion} & \textbf{Count} & \textbf{Share} \\
\tabmid
Horizon overflow & First irreversible action precedes failure by $>H$ visible actions & $84$ & $42\%$ \\
\addlinespace[3pt]
Execution error & Intended action class fits, arguments or execution fail & $52$ & $26\%$ \\
\addlinespace[3pt]
Sketch aliasing & $\zeta$ merges actions with distinct environment effects & $36$ & $18\%$ \\
\addlinespace[3pt]
Teacher support & No sampled continuation supplies a valid target & $28$ & $14\%$ \\
\bottomrule
\end{tabularx}
\caption{Blind failure audit over $200$ failed external episodes (two coders, $25$ initial disagreements, $\kappa=0.82$), matching the shares in the Limitations and Impact section.}
\label{tab:failure-audit}
\end{table}

\subsection{Blind Failure Audit}
The audit uniformly samples $200$ failed episodes across the four external benchmarks.
Annotators inspect environment-visible actions and state transitions while blind to method identity, assigning one primary label per episode under \mbox{Table~\ref{tab:failure-audit}}.
Two annotators independently code all $200$ episodes and initially disagree on $25$ ($\kappa=0.82$), which a third annotator resolves to yield the final counts.

\subsection{Selection of the Figure~\ref{fig:case} Episode}
The episode in Figure~\ref{fig:case} follows a fixed selection rule.
Pairing the $750$ $\tau^2$-Airline evaluation rollouts of mode~A and \react{}-SFT by task, seed, and trial produces a pool containing $324$ mode~A successes and $528$ \react{}-SFT failures.
A pair qualifies when mode~A succeeds, \react{}-SFT fails, and the state evaluator labels as irreversible the first action after which the two environment states differ.

Among the $29$ qualifying pairs, the rule selects the pair of median length and breaks ties by the lexicographic order of the first differing action.
The chosen episode contains $12$ visible actions with its full stored forecast matrix.

\end{document}